\documentclass[sigconf,authorversion,nonacm]{acmart}
\usepackage{caption}
\usepackage{multirow}
\usepackage{xcolor}
\usepackage{graphicx}
\usepackage{epstopdf}
\usepackage{url}
\usepackage{comment}
\usepackage{caption}
\usepackage{subcaption}
\usepackage{booktabs}
\usepackage{tabularx}
\usepackage{array}
\newcolumntype{P}[1]{>{\raggedright\arraybackslash}p{#1}}
\usepackage{makecell}

\usepackage{tikz}
\usepackage{pgfplots}
\pgfplotsset{compat=1.18}

\AtBeginDocument{%
  \providecommand\BibTeX{{%
  \normalfont 
  \kern-0.5em{\scshape i\kern-0.25em b}\kern-0.8em\TeX}
  }}
\setcopyright{acmlicensed}
\copyrightyear{2026}
\acmYear{2026}
\acmDOI{XXXXXXX.XXXXXXX}
\acmISBN{978-1-4503-XXXX-X/2018/06}

\graphicspath{{plots/}}
\begin{document}

\title{Faithfulness Under Pressure: Evaluating Hallucination Detectors for Financial RAG}



\author{Mingshu Li}
\email{mingshu.li@blackrock.com}
\affiliation{%
  \institution{BlackRock, Inc.}
  \city{Atlanta}
  \state{GA}
  \country{USA}
}    

\author{Jingrao Lyu}
\email{jingrao.lyu@blackrock.com}
\affiliation{%
  \institution{BlackRock, Inc.}
  \city{Atlanta}
  \state{GA}
  \country{USA}
}    

\author{Nathalia Castellanos}
\email{nathalia.castellanos@blackrock.com}
\affiliation{%
  \institution{BlackRock, Inc.}
  \city{Atlanta}
  \state{GA}
  \country{USA}
}    

\author{Kriti Dutta}
\email{kriti.dutta@blackrock.com}
\affiliation{%
  \institution{BlackRock, Inc.}
  \city{Gurgaon}
  \state{HR}
  \country{India}
}    

\author{Adam Boncz}
\email{adam.boncz@blackrock.com}
\affiliation{%
  \institution{BlackRock, Inc.}
  \city{Budapest}
  \country{Hungary}
}

\author{Anna Grigoryan}
\email{anna.grigoryan@blackrock.com}
\affiliation{%
  \institution{BlackRock, Inc.}
  \city{New York, NY}
  \country{USA}
}

\author{Mate T\'{o}th}
\email{mate.toth@blackrock.com}
\affiliation{%
  \institution{BlackRock, Inc.}
  \city{Budapest}
  \country{Hungary}
}

\author{Dhagash Mehta}
\email{dhagash.mehta@blackrock.com}
\affiliation{%
  \institution{BlackRock, Inc.}
  \city{New York, NY}
  \country{USA}
}

\renewcommand{\shortauthors}{Li et al.}


\begin{abstract}
Retrieval-augmented generation (RAG) is increasingly used in financial applications where generated answers must be grounded in specific documents, filings, or disclosures. Yet even with relevant context, answers may contradict, overextend, or misinterpret the supplied evidence. This paper presents a comparative study of intrinsic hallucination detection for financial RAG, where the task is to determine whether an answer is faithful to a supplied question–context pair. We evaluate DSPy-based prompt optimization, fine-tuned detectors, encoder-based detectors, and LLM-as-Judge frameworks across public benchmarks and finance-specific settings. To examine finance-specific behavior, we construct FinDER-HD, a balanced hallucination-detection benchmark derived from FinDER by synthesizing unfaithful counterparts for faithful financial question–context–answer examples. We further evaluate filing-scale robustness on PHANTOM, which varies context length, evidence position, and filing type. Results show that detector performance varies substantially across datasets, financial topics, reasoning types, and context regimes. DSPy-based prompt optimization is competitive under limited supervision, but robustness differs markedly by optimization strategy: demonstration-heavy methods perform strongly in short contexts yet degrade more sharply as context grows, whereas COPRO and especially GEPA remain substantially more stable. Selected LLM-as-Judge methods also perform strongly in finance-specific settings, but their operating behavior depends on threshold choice and prediction bias. These findings motivate deployment-oriented evaluation of financial RAG guardrails beyond aggregate F1, including finance-specific robustness, filing-scale stress testing, prediction bias, threshold calibration, and context-window feasibility.
\end{abstract}

\maketitle

\graphicspath{ {plots/} }

\section{Introduction}

Retrieval-augmented generation (RAG) has become a common architecture for applying large language models (LLMs) to knowledge-intensive domains by conditioning generation on retrieved or supplied documents~\cite{gao2023retrieval}. Retrieval improves grounding but does not eliminate hallucination: generated answers may still contradict the context, introduce unsupported details, misinterpret numerical information, or draw conclusions not entailed by the supplied evidence, a failure mode especially consequential in finance, where RAG outputs may support investment research, risk review, regulatory analysis, and client reporting.

This paper studies hallucination detection as intrinsic faithfulness verification: given a question, context, and answer, the detector decides whether the answer is supported by the provided context, rather than whether it is true with respect to external world knowledge~\cite{huang2025survey}. This distinction matters for financial RAG: an answer may be factually plausible yet unsafe if it cannot be traced to the relevant filing or disclosure, while a detector should not rely on external knowledge to validate claims absent from the supplied
evidence. Recent RAG evaluation frameworks accordingly treat faithfulness or groundedness as a distinct dimension of system quality, separate from retrieval relevance and answer usefulness~\cite{es2024ragas,saad-falcon-etal-2024-ares,Yu_2025}.

\subsection{Previous Work and Our Contributions}
Existing hallucination detection resources advance this problem but leave deployment-relevant gaps. RAGTruth offers span-level hallucination annotations~\cite{niu-etal-2024-ragtruth}, and HaluBench (introduced with
Lynx) supports binary classification across real-world domains~\cite{ravi2024lynx}. Methodologically, prior work spans fine-tuned detectors (Lynx, Granite Guardian~\cite{ravi2024lynx,padhi2024granite}), encoder-based span/token detectors (LettuceDetect~\cite{kovacs2025lettucedetect}), LLM-as-Judge frameworks (RAGAS~\cite{es2024ragas}), and prompt-optimization systems (DSPy~\cite{khattab2023dspy}), differing in annotation granularity, output format, calibration requirements, context-window demands, and training-distribution dependence, such that performance rarely generalizes cleanly from general-purpose to specialized financial settings. Recent fine-grained RAG evaluation frameworks likewise emphasize diagnostic, failure-mode-level evaluation over aggregate metrics~\cite{ru2024ragchecker}.

Finance introduces challenges general benchmarks do not fully capture. Financial documents combine narrative disclosures, numerical tables, footnotes, legal statements, risk factors, governance language, and forward-looking commentary, often spanning long annual reports, proxy statements, and regulatory filings; faithfulness errors may arise from unsupported qualitative interpretation, incorrect arithmetic, entity or period confusion, or compositional reasoning across evidence pieces. Long-context LLMs are known to use context unevenly, degrading when relevant evidence sits mid-input~\cite{liu2024lost}, and irrelevant or weakly relevant passages can distract models and degrade outputs~\cite{gao2026first,amiraz-etal-2025-distracting}, suggesting hallucination detection itself may be sensitive to context length, evidence position, distractor content, and input feasibility. These limitations compound with deployment concerns: many detectors output continuous scores requiring threshold selection~\cite{sarmah2024choose}, others require level-specific aggregation (token, span, sentence, claim, response), and error types carry asymmetric costs, an over-predicted \texttt{PASS} may let unsupported answers through, while an over-predicted \texttt{FAIL} blocks faithful answers and increases review burden. Reliable evaluation therefore requires more than a single aggregate F1 score: it should assess robustness across subdomains, reasoning types, context regimes, calibration behavior, prediction distributions, and context-window feasibility.

To address these gaps, we conduct a cross-family comparative study of intrinsic hallucination detection for financial RAG: DSPy-based prompt optimization, fine-tuned detectors, encoder-based detectors, and LLM-as-Judge frameworks across public benchmarks and finance-specific settings, making three contributions. First, beyond HaluBench and RAGTruth, we construct FinDER-HD, a balanced hallucination detection benchmark built from FinDER~\cite{choi2025finder} by synthesizing intrinsically hallucinated counterparts for faithful financial question--context--answer examples, enabling controlled analysis by financial topic and reasoning type. Second, we evaluate filing-scale robustness on PHANTOM, a SEC-filing-based benchmark varying context length, evidence position, and filing type~\cite{ji2026phantom}. Third, together these experiments characterize detectors across two complementary dimensions largely unexamined jointly by prior work, which has evaluated detectors either on general-purpose benchmarks or within individual benchmark formulations: semantic/reasoning heterogeneity (FinDER-HD) and long-context deployment stress (PHANTOM). Across these settings, we find that detector rankings are highly regime-dependent, with particularly large differences emerging under finance-specific reasoning and long-context conditions.

\section{Methodology and Implementation}

\paragraph{\textbf{Datasets.}}
We evaluate hallucination detection across public and finance-specific benchmarks under a common intrinsic faithfulness formulation: given a question, context, and answer, the detector predicts whether the answer is supported by the provided context. We subsampled from four subsets in HaluBench: FinanceBench, PubMedQA, DROP, and CovidQA, representing different domains, with 250 examples each and balanced hallucinated/non-hallucinated labels, following the Lynx-style experimental setup. RAGTruth QA contains 3,448 examples with span-level hallucination annotations; for binary evaluation, examples with non-empty hallucination spans are treated as hallucinated.

To evaluate finance-domain reasoning, we construct a hallucination-detection benchmark from FinDER, hereafter denoted \emph{FinDER-HD}. Starting from the original faithful financial question--context--answer triplets, we synthesize one intrinsically hallucinated counterpart by preserving the question and context while modifying the answer to introduce unsupported or contradictory content (using \texttt{GPT-4o mini}). This yields a balanced benchmark of 5,703 faithful and 5,703 synthesized hallucinated examples across eight financial topics: Accounting, Company Overview, Financials, Footnotes, Governance, Legal, Risk, and Shareholder Return. FinDER also supports reasoning-type analysis across qualitative reasoning and quantitative operations, including addition, subtraction, multiplication, division, and compositional reasoning. We manually inspected synthesized examples during dataset construction to verify that the modified answers remained responsive to the original question while introducing unsupported or contradictory content relative to the provided reference. Invalid generations, including answers that remained faithful or became incoherent, were regenerated.

To evaluate long-context robustness, we additionally use PHANTOM, a financial hallucination detection benchmark constructed from SEC filings. It varies context length from 500 tokens to 2K, 5K, 10K, 20K, and 30K tokens; places the evidence-bearing segment at the beginning, middle, or end of the input; and includes filing-type variation such as 10-K and DEF 14A. For prompt-optimization experiments, we use small training sets sampled from the corresponding training splits and evaluate on the associated test conditions. Model--condition pairs that exceed the model input limit are excluded from aggregate performance and reported separately as infeasible.

\begin{table}[htbp]
\centering
\caption{Dataset Summary}
\label{tab:dataset_summary}
\scriptsize
\setlength{\tabcolsep}{2.8pt}
\renewcommand{\arraystretch}{1.05}
\begin{tabularx}{\columnwidth}{l c c X}
\toprule
\textbf{Dataset} & \textbf{\# Eval.} & \textbf{Labels} & \textbf{Evaluation Axes} \\
\midrule
HaluBench & 4$\times$250 & Binary & FinanceBench, PubMedQA, DROP, CovidQA \\
RAGTruth QA & 3,448 & Span/Binary & QA faithfulness; span-derived hallucination labels \\
FinDER-HD & 11,406 & Binary & Financial topic and reasoning type \\
PHANTOM & 30,886 & Binary & Context length, evidence position, filing type \\
\bottomrule
\end{tabularx}
\end{table}

\paragraph{\textbf{Methods.}}
We compare four families of hallucination detectors. DSPy-based prompt optimization methods use labeled training pools to select demonstrations or optimize instructions, including BootstrapFewShot (BFS), BootstrapFewShot with Optuna (BFS+Optuna), KNNFewShot, COPRO, MIPRO~\cite{opsahl2024optimizing}, GEPA~\cite{agrawal2026gepa}, and BetterTogether~\cite{soylu2024fine}. Baseline refers to the \texttt{ChainofThought} program in DSPy. Fine-tuned detectors include Lynx and Granite variants, which output binary labels or sentence-level faithfulness scores. Encoder-based detectors, represented by LettuceDetect, identify unsupported spans or tokens and are aggregated to an example-level binary label. LLM-as-Judge frameworks, including RAGAS, DeepEval, Uptrain, Arize, CometML, and Artkit, use prompted LLMs to produce binary judgments or continuous hallucination/faithfulness scores that are thresholded for binary evaluation. Unless otherwise noted, PASS/faithful is treated as the positive class throughout the main experiments.

\begin{table*}[t]
\centering
\caption{Hallucination Detection Methodology Overview}
\label{tab:methodology_overview}
\scriptsize
\begin{tabular}{p{1.55cm} p{2.55cm} p{3.4cm} p{8.2cm}}
\toprule
\textbf{Family} & \textbf{Method} & \textbf{Output / Processing} & \textbf{Description} \\
\midrule
\multirow{7}{*}{DSPy}
 & BootstrapFewShot          & Binary label & Selects bootstrapped demonstrations from a teacher module for few-shot prompting under limited supervision. \\
 & BFS+Optuna                & Binary label & BootstrapFewShot with Optuna-based hyperparameter search over demonstration sets. \\
 & KNNFewShot                & Binary label & Retrieves top-$k$ semantically similar training examples as query-specific demonstrations. \\
 & COPRO                     & Binary label & Coordinate-ascent-style instruction refinement. \\
 & MIPRO                     & Binary label & Joint Bayesian optimization of instructions and demonstrations. \\
 & GEPA                      & Binary label & Reflective evolution of prompt candidates from execution-trajectory feedback. \\
 & BetterTogether            & Binary label & Alternates prompt optimization and fine-tuning within DSPy. \\
\midrule
\multirow{4}{*}{Fine-tuned}
 & Lynx-8B                   & Binary label & Llama-3-8B-Instruct detector fine-tuned on HaluBench.$^{\dagger}$ \\
 & Lynx-70B-4bit              & Binary label & Quantized Llama-3-70B-Instruct detector fine-tuned on HaluBench.$^{\dagger}$ \\
 & Granite-3.2-8B-LoRA        & Sentence-level score; averaged, threshold 0.5 & Outputs sentence-level faithfulness scores aggregated into a hallucination-risk estimate. \\
 & Granite-Guardian-3.2-5B    & Binary label & Predicts hallucination risk directly as a binary label. \\
\midrule
Encoder & LettuceDetect Base/Large & Token/span label w/ confidence; aggregated to binary & ModernBERT-based detector trained on RAGTruth; span/token predictions aggregated to an example-level label. \\
\midrule
\multirow{7}{*}{LLM-as-Judge}
 & RAGAS (Faithfulness)      & Score (0,1), threshold 0.5 & Proportion of answer claims supported by the context.$^{\ddagger}$ \\
 & RAGAS (AspectCritic)      & Binary label & AspectCritic prompt for binary hallucination classification. \\
 & DeepEval                  & Score (0,1) w/ reasoning, threshold 0.5 & Self-reasoned faithfulness score.$^{\ddagger}$ \\
 & Uptrain                   & Fact-level scores (0, 0.5, 1), threshold 0.5 & Aggregates fact-level scores into a hallucination-risk estimate. \\
 & Arize                     & Binary label w/ reference text & Predicts hallucination from the answer and reference context. \\
 & CometML                   & Score (0,1) w/ reasoning, threshold 0.5 & Self-reasoned hallucination score.$^{\S}$ \\
 & Artkit                    & Score (0,1) w/ reasoning, threshold 0.5 & Self-reasoned faithfulness score.$^{\ddagger}$ \\
\bottomrule
\end{tabular}

\vspace{2mm}
\begin{minipage}{\linewidth}
\scriptsize
\textit{Note:} {$^{\dagger}$Maximum sequence length 8K tokens. \quad $^{\ddagger}$Lower scores indicate hallucination risk. \quad $^{\S}$Higher scores indicate hallucination risk.}
\end{minipage}
\vspace{0mm}
\end{table*}

\paragraph{\textbf{Evaluation protocol.}}
DSPy methods are evaluated under small and large training regimes. For HaluBench, the small and large settings use 10 and 50 training examples, respectively, with 200 test examples per subset. For RAGTruth, we use 10/3,438 and 50/3,398 train/test splits. For FinDER-HD, we use 100 and 500 training examples and evaluate on the remaining augmented benchmark. For PHANTOM, we sample 10 and 50 examples per training filing type from the 8-K and 497K training splits, and evaluate on the original test split containing 10-K and DEF 14A filings. Non-DSPy methods are training-size independent in our evaluation. Unless otherwise specified, we report F1, accuracy, precision, and recall under the binary faithfulness label. For score-based methods, we apply the 0.5 midpoint threshold. For PHANTOM positional analysis, we compare beginning-, middle-, and end-position F1 across paired method configurations at each context length using the Friedman test. Where the omnibus test is significant, we use directional paired Wilcoxon signed-rank comparisons with Holm correction across the three positional contrasts. Infeasible method–condition pairs are excluded using complete-case pairing within each context length.

\paragraph{\textbf{Implementation details.}}
All DSPy prompt-optimization and LLM-as-Judge experiments use \texttt{GPT-4o} as the base LLM. Unless otherwise stated, BootstrapFewShot uses \texttt{max\_bootstrapped\_demos=8} and \texttt{max\_labeled\_demos=16}; Optuna and random-search variants use three candidate programs; KNNFewShot uses $K=8$, and \texttt{text-embedding-3-small} for demonstration retrieval; COPRO uses breadth 5 and depth 3; MIPROv2 uses three candidates, 15 trials, minibatch size 25, and 10 minibatch full-evaluation steps; and GEPA is run with \texttt{reflection\_minibatch\_size=3}. Detailed prompt templates are provided in the Appendix~\ref{app:prompt}.

\section{Results}

\subsection{Cross-Benchmark Performance}

Table~\ref{tab:overall_micro_f1_expanded} reports micro-F1 across HaluBench, RAGTruth, and FinDER-HD. The results show that hallucination detection performance is highly benchmark-dependent. DSPy-based prompt optimization is consistently competitive under limited supervision, with BootstrapFewShot, BootstrapFewShot with Optuna, KNNFewShot, COPRO, MIPRO, and GEPA all achieving strong results in at least one setting. However, no method family dominates uniformly. LettuceDetect achieves the strongest RAGTruth performance, consistent with its span-level training objective, but generalizes poorly to FinDER-HD. Conversely, several DSPy and LLM-as-Judge methods, especially BootstrapFewShot with Optuna and CometML, perform strongly on FinDER-HD. These shifts indicate that public benchmark performance alone is insufficient to predict finance-domain faithfulness detection behavior.

The cross-benchmark results also highlight the importance of task and annotation alignment. Fine-tuned models such as Lynx and Granite variants show dataset-dependent behavior, while LLM-as-Judge methods are heterogeneous: some frameworks are competitive, whereas others require better thresholding or task alignment. Moreover, increasing model size does not consistently improve hallucination detection: larger or more specialized models may perform better on some benchmarks but fail to generalize reliably across domains. For example, Lynx-70B-4bit improves over Lynx-8B on some datasets, including FinDER-HD, but this gain comes with substantially greater computational overhead. Granite variants also exhibit divergent behavior, reflecting potentially different optimization objectives and calibration profiles. This motivates the more fine-grained FinDER-HD and PHANTOM analyses below.

\begin{table}[htbp]
\centering
\caption{Overall hallucination detection performance measured by micro-F1 across benchmarks. }
\label{tab:overall_micro_f1_expanded}
\scriptsize
\setlength{\tabcolsep}{3pt}
\renewcommand{\arraystretch}{1.12}
\begin{tabular}{llcccccc}
\toprule
\textbf{Family} & \textbf{Method} &
\multicolumn{2}{c}{\textbf{HaluBench}} &
\multicolumn{2}{c}{\textbf{RAGTruth}} &
\multicolumn{2}{c}{\textbf{FinDER-HD}} \\
\cmidrule(lr){3-4} \cmidrule(lr){5-6} \cmidrule(lr){7-8}
& & \textbf{Small} & \textbf{Large} & \textbf{Small} & \textbf{Large} & \textbf{Small} & \textbf{Large} \\
\midrule
\multirow{7}{*}{DSPy}
& Baseline & 0.8717 & 0.8462 & 0.7154 & 0.7184 & 0.8402 & 0.8305 \\
& BFS & 0.8787 & 0.8837 & 0.7060 & 0.7050 & 0.8018 & \textbf{0.9030} \\
& BFS+Optuna & \textbf{0.8900} & 0.8805 & 0.7422 & 0.7422 & \textbf{0.9323} & 0.8757 \\
& KNNFewShot & 0.8793 & \textbf{0.9070} & 0.7270 & 0.7278 & 0.7900 & 0.8191 \\
& COPRO & 0.8717 & 0.8626 & 0.7158 & 0.7208 & 0.8601 & 0.8601 \\
& MIPRO & 0.8785 & 0.8707 & 0.7220 & 0.7221 & 0.8160 & 0.8849 \\
& GEPA & -- & 0.8466 & -- & 0.7176 & 0.8240 & 0.8385 \\
\midrule
\multirow{4}{*}{Fine-tuned}
& Lynx-8B & \multicolumn{2}{c}{0.7781*} & \multicolumn{2}{c}{0.6980} & \multicolumn{2}{c}{0.6718} \\
& Lynx-70B-4bit & \multicolumn{2}{c}{0.8295*} & \multicolumn{2}{c}{0.6932} & \multicolumn{2}{c}{0.8638} \\
& Granite-3.2-8B-LoRA & \multicolumn{2}{c}{0.2936} & \multicolumn{2}{c}{0.4061} & \multicolumn{2}{c}{0.2422} \\
& Granite-Guardian-3.2-5B & \multicolumn{2}{c}{0.5672} & \multicolumn{2}{c}{0.6499} & \multicolumn{2}{c}{0.8620} \\
\midrule
Encoder
& LettuceDetect & \multicolumn{2}{c}{0.5124} & \multicolumn{2}{c}{\textbf{0.9389*}} & \multicolumn{2}{c}{0.2937} \\
\midrule
\multirow{8}{*}{LLM-as-Judge}
& RAGAS (Faithfulness) & \multicolumn{2}{c}{0.7135} & \multicolumn{2}{c}{0.6956} & \multicolumn{2}{c}{0.5722} \\
& RAGAS (AspectCritic) & \multicolumn{2}{c}{0.6760} & \multicolumn{2}{c}{0.7051} & \multicolumn{2}{c}{0.7451} \\
& DeepEval & \multicolumn{2}{c}{0.6400} & \multicolumn{2}{c}{0.6058} & \multicolumn{2}{c}{0.7206} \\
& Uptrain & \multicolumn{2}{c}{0.7368} & \multicolumn{2}{c}{0.7982} & \multicolumn{2}{c}{0.7982} \\
& Arize & \multicolumn{2}{c}{0.6860} & \multicolumn{2}{c}{0.7019} & \multicolumn{2}{c}{0.8161} \\
& CometML & \multicolumn{2}{c}{0.6638} & \multicolumn{2}{c}{0.7053} & \multicolumn{2}{c}{0.9161} \\
& Artkit & \multicolumn{2}{c}{0.4778} & \multicolumn{2}{c}{0.6317} & \multicolumn{2}{c}{0.8961} \\
\bottomrule
\end{tabular}

\vspace{2mm}
\begin{minipage}{\linewidth}
\scriptsize
\textit{Note:} * indicates the method was fine-tuned on (a subset of) this benchmark's training distribution; these cells are not directly comparable to zero/few-shot cells in the same column.
\end{minipage}
\vspace{0mm}
\end{table}

\subsection{Finance-Domain Robustness on FinDER-HD}

FinDER-HD exposes substantial variation across both financial topics and reasoning types. Table~\ref{tab:finder_topic_f1} shows that Accounting, Financials, and Risk are generally less challenging for strong methods, whereas Company Overview, Governance, Legal, and Shareholder Return produce larger performance drops. This suggests that financial topic is not merely a metadata attribute, but an important source of evaluation heterogeneity. Across topics, BootstrapFewShot with Optuna and CometML are among the most stable methods, while Granite-3.2-8B-LoRA-Instruct and LettuceDetect show weak discriminative power. Table~\ref{tab:finder_reasoning_f1} further shows that performance also depends on reasoning type: methods that perform well on qualitative questions do not necessarily remain reliable on quantitative, arithmetic, or compositional questions. LettuceDetect is especially weak on arithmetic-heavy categories, which may reflect the difficulty of detecting calculation or multi-step inference errors through token-level unsupported-span detection, potentially compounded by domain and annotation shift from its training distribution. By contrast, stronger DSPy methods and CometML maintain comparatively high performance across qualitative and quantitative settings. Together, these results show that finance-domain faithfulness evaluation should account for both what type of financial content is being evaluated and what kind of reasoning is required. Detectors respond differently depending on whether the relevant evidence is explicit, numerical, or tabular, versus narrative, implicit, or semantically dense. As a result, aggregate performance can obscure important failure modes that only become visible through topic- and reasoning-level evaluation.

\begin{figure}[htbp]
\centering
\includegraphics[width=0.9\columnwidth]{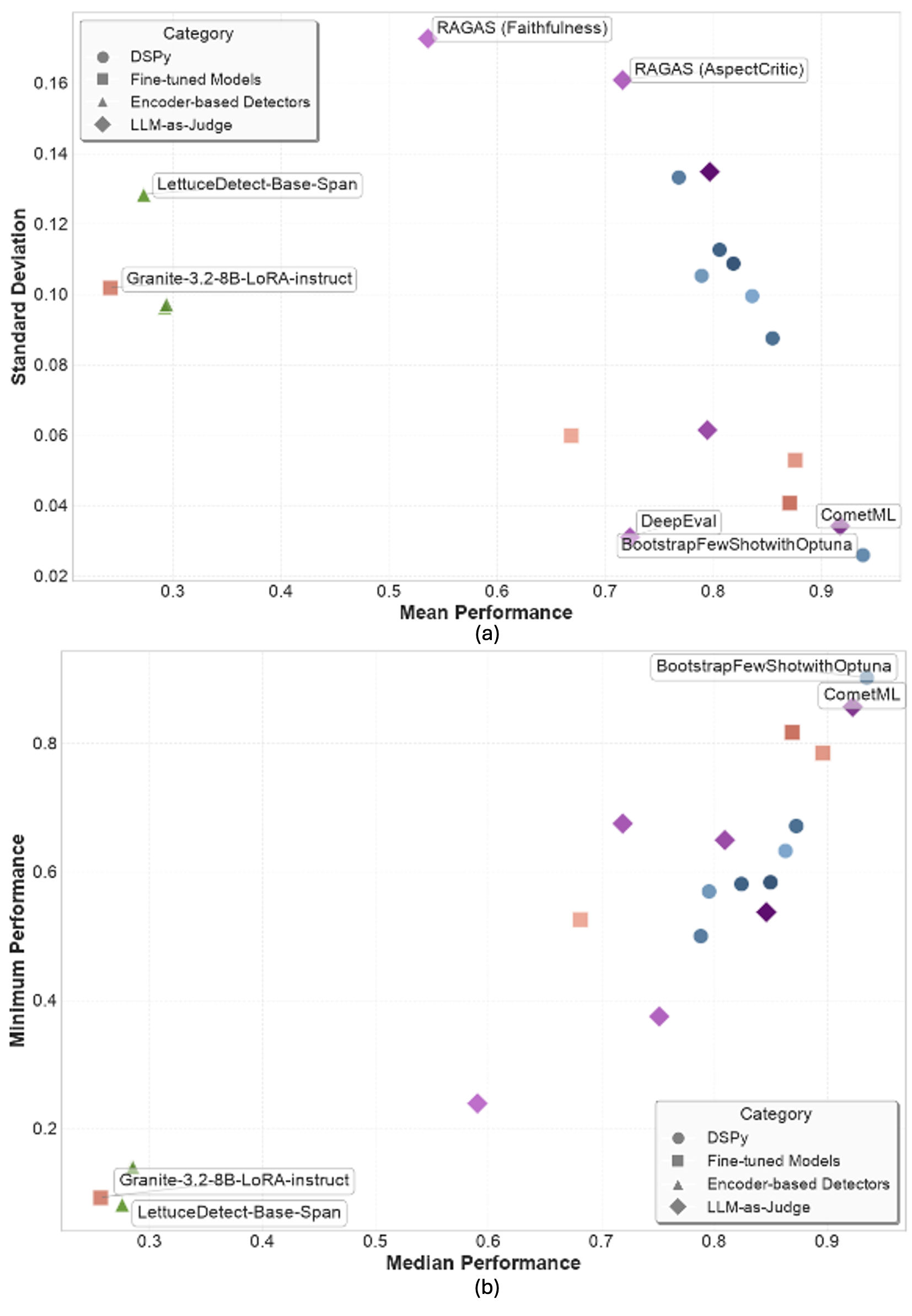}
\begin{minipage}{\linewidth}
\scriptsize
\textit{Note:} Methods closer to the lower-/upper-right corner exhibit stronger typical and worst-case performance.
\end{minipage}
\caption{Robustness across FinDER-HD financial topics: (a) Mean vs standard deviation; (b) Median vs minimum. }
\label{fig:robustness-check}
\vspace{0mm}
\end{figure}

\begin{figure*}[htbp]
\centering
\includegraphics[width=\textwidth]{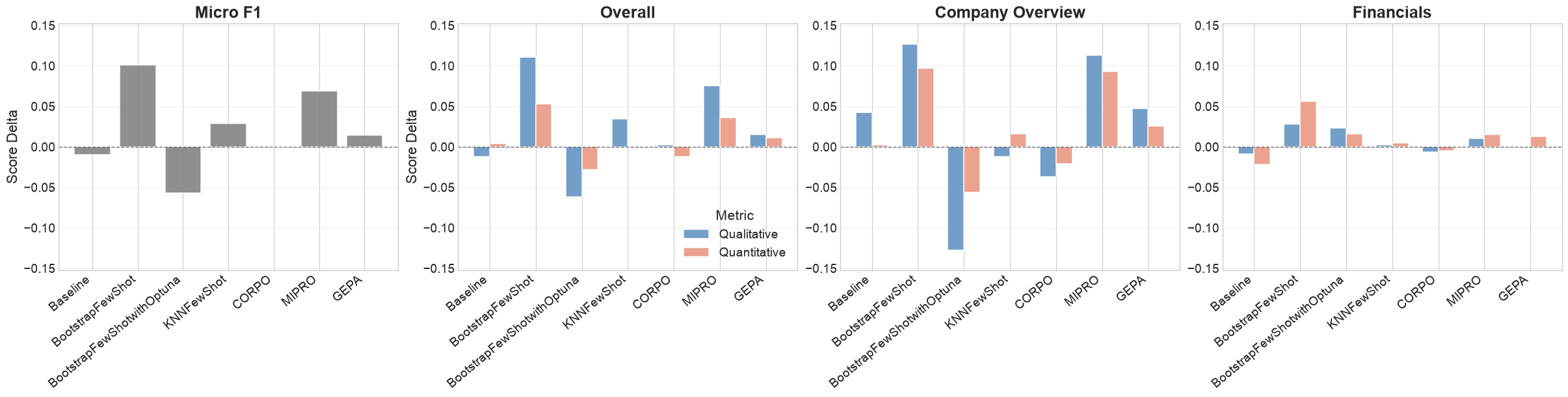}
\vspace{2pt}
\begin{minipage}{\linewidth}
\scriptsize
\textit{Note:} Score delta (Larger - Smaller training set).
\end{minipage}
\vspace{0mm}
\caption{Effect of DSPy training-set size on FinDER-HD F1.}
\label{fig:dspy_scaling}
\end{figure*}

Figure~\ref{fig:robustness-check} summarizes topic-level robustness on FinDER-HD. BootstrapFewShot with Optuna and CometML combine high average performance with strong worst-case performance across topics, whereas Granite-3.2-8B-LoRA-Instruct and LettuceDetect occupy the low-performance region. At the system level, DSPy methods cluster in the higher-performing region, whereas fine-tuned and LLM-as-Judge methods are more dispersed. Figure~\ref{fig:dspy_scaling} shows that larger DSPy training sets do not yield uniform gains: BootstrapFewShot and MIPRO often benefit from additional demonstrations, while BootstrapFewShot with Optuna can degrade in some slices. This non-monotonic behavior suggests that increasing the training pool blindly does not necessarily improve prompt optimization; one possible explanation is greater sensitivity to demonstration selection, training-set composition, or overfitting. Thus, demonstration quality and selection strategy matter as much as training-set size.

\begin{table*}[htbp]
\centering
\caption{FinDER-HD question-category F1 scores. Best score in each column is bolded.}
\label{tab:finder_topic_f1}
\scriptsize
\setlength{\tabcolsep}{2.5pt}
\renewcommand{\arraystretch}{1.08}
\begin{tabular}{ll*{8}{cc}}
\toprule
\textbf{Family} & \textbf{Method}
& \multicolumn{2}{c}{\textbf{Accounting}}
& \multicolumn{2}{c}{\textbf{Company}}
& \multicolumn{2}{c}{\textbf{Financials}}
& \multicolumn{2}{c}{\textbf{Footnotes}}
& \multicolumn{2}{c}{\textbf{Governance}}
& \multicolumn{2}{c}{\textbf{Legal}}
& \multicolumn{2}{c}{\textbf{Risk}}
& \multicolumn{2}{c}{\textbf{Shareholder}} \\
\cmidrule(lr){3-4}\cmidrule(lr){5-6}\cmidrule(lr){7-8}\cmidrule(lr){9-10}
\cmidrule(lr){11-12}\cmidrule(lr){13-14}\cmidrule(lr){15-16}\cmidrule(lr){17-18}
& & S & L & S & L & S & L & S & L & S & L & S & L & S & L & S & L \\
\midrule
\multirow{7}{*}{DSPy}
& Baseline & 0.9467 & 0.9295 & 0.7716 & 0.7838 & 0.9110 & 0.8973 & 0.8764 & 0.8689 & 0.6331 & 0.6033 & 0.8493 & 0.8384 & 0.8935 & 0.8771 & 0.8060 & 0.7949 \\
& BFS & 0.9002 & \textbf{0.9695} & 0.7797 & 0.8836 & 0.8994 & \textbf{0.9384} & 0.8360 & \textbf{0.9306} & 0.5702 & 0.7578 & 0.7470 & 0.9014 & 0.8111 & 0.9174 & 0.7652 & \textbf{0.9108} \\
& BFS+Optuna & \textbf{0.9677} & 0.9607 & \textbf{0.9281} & 0.8578 & 0.9128 & 0.9204 & 0.9255 & 0.8953 & \textbf{0.9022} & 0.6974 & \textbf{0.9423} & 0.8693 & \textbf{0.9776} & 0.9164 & \textbf{0.9468} & 0.8643 \\
& KNNFewShot & 0.8974 & 0.9199 & 0.7702 & 0.7793 & 0.9088 & 0.9111 & 0.8471 & 0.8596 & 0.4994 & 0.6049 & 0.7243 & 0.8075 & 0.8051 & 0.8393 & 0.6916 & 0.7316 \\
& COPRO & 0.9528 & 0.9562 & 0.8353 & 0.8081 & 0.9119 & 0.9055 & 0.8889 & 0.8958 & 0.6719 & 0.6405 & 0.8554 & 0.8559 & 0.9143 & \textbf{0.9506} & 0.8080 & 0.8260 \\
& MIPRO & 0.9276 & 0.9515 & 0.7624 & 0.8609 & 0.9159 & 0.9284 & 0.8431 & 0.9163 & 0.5807 & 0.7528 & 0.8051 & 0.8629 & 0.8694 & 0.9103 & 0.7965 & 0.8683 \\
& GEPA & 0.9220 & 0.9401 & 0.7612 & 0.7921 & 0.9041 & 0.9088 & 0.8571 & 0.8676 & 0.5837 & 0.5919 & 0.8420 & 0.8475 & 0.8797 & 0.9024 & 0.7965 & 0.8090 \\
\midrule
\multirow{4}{*}{Fine-tuned}
& Lynx-8B & \multicolumn{2}{c}{0.6727} & \multicolumn{2}{c}{0.6883} & \multicolumn{2}{c}{0.7199} & \multicolumn{2}{c}{0.6724} & \multicolumn{2}{c}{0.5255} & \multicolumn{2}{c}{0.6764} & \multicolumn{2}{c}{0.7026} & \multicolumn{2}{c}{0.6867} \\
& Lynx-70B-4bit & \multicolumn{2}{c}{0.9312} & \multicolumn{2}{c}{\textbf{0.9153}} & \multicolumn{2}{c}{0.7849} & \multicolumn{2}{c}{0.8320} & \multicolumn{2}{c}{0.8299} & \multicolumn{2}{c}{0.8893} & \multicolumn{2}{c}{0.9184} & \multicolumn{2}{c}{0.9022} \\
& Granite-3.2-8B-LoRA & \multicolumn{2}{c}{0.3905} & \multicolumn{2}{c}{0.3186} & \multicolumn{2}{c}{0.1581} & \multicolumn{2}{c}{0.2488} & \multicolumn{2}{c}{0.0924} & \multicolumn{2}{c}{0.2633} & \multicolumn{2}{c}{0.1451} & \multicolumn{2}{c}{0.3158} \\
& Granite-Guardian-3.2-5B & \multicolumn{2}{c}{0.8916} & \multicolumn{2}{c}{0.8871} & \multicolumn{2}{c}{0.8175} & \multicolumn{2}{c}{0.8338} & \multicolumn{2}{c}{0.8499} & \multicolumn{2}{c}{0.8978} & \multicolumn{2}{c}{0.9407} & \multicolumn{2}{c}{0.8447} \\
\midrule
Encoder
& LettuceDetect & \multicolumn{2}{c}{0.4122} & \multicolumn{2}{c}{0.3321} & \multicolumn{2}{c}{0.0820} & \multicolumn{2}{c}{0.1767} & \multicolumn{2}{c}{0.1636} & \multicolumn{2}{c}{0.4033} & \multicolumn{2}{c}{0.3947} & \multicolumn{2}{c}{0.2194} \\
\midrule
\multirow{7}{*}{LLM-as-Judge}
& RAGAS (Faithfulness) & \multicolumn{2}{c}{0.5956} & \multicolumn{2}{c}{0.5747} & \multicolumn{2}{c}{0.7485} & \multicolumn{2}{c}{0.6099} & \multicolumn{2}{c}{0.2394} & \multicolumn{2}{c}{0.6294} & \multicolumn{2}{c}{0.3039} & \multicolumn{2}{c}{0.5843} \\
& RAGAS (AspectCritic) & \multicolumn{2}{c}{0.8496} & \multicolumn{2}{c}{0.7288} & \multicolumn{2}{c}{0.8689} & \multicolumn{2}{c}{0.8093} & \multicolumn{2}{c}{0.3750} & \multicolumn{2}{c}{0.7114} & \multicolumn{2}{c}{0.6077} & \multicolumn{2}{c}{0.7733} \\
& DeepEval & \multicolumn{2}{c}{0.7824} & \multicolumn{2}{c}{0.7402} & \multicolumn{2}{c}{0.7208} & \multicolumn{2}{c}{0.7129} & \multicolumn{2}{c}{0.6757} & \multicolumn{2}{c}{0.7003} & \multicolumn{2}{c}{0.7163} & \multicolumn{2}{c}{0.7307} \\
& Uptrain & \multicolumn{2}{c}{0.8474} & \multicolumn{2}{c}{0.8165} & \multicolumn{2}{c}{0.8218} & \multicolumn{2}{c}{0.8284} & \multicolumn{2}{c}{0.6492} & \multicolumn{2}{c}{0.8013} & \multicolumn{2}{c}{0.7996} & \multicolumn{2}{c}{0.7889} \\
& Arize & \multicolumn{2}{c}{0.9013} & \multicolumn{2}{c}{0.7646} & \multicolumn{2}{c}{0.9182} & \multicolumn{2}{c}{0.8975} & \multicolumn{2}{c}{0.5378} & \multicolumn{2}{c}{0.8449} & \multicolumn{2}{c}{0.6600} & \multicolumn{2}{c}{0.8468} \\
& CometML & \multicolumn{2}{c}{0.9672} & \multicolumn{2}{c}{0.9010} & \multicolumn{2}{c}{\textbf{0.9273}} & \multicolumn{2}{c}{\textbf{0.9288}} & \multicolumn{2}{c}{\textbf{0.8579}} & \multicolumn{2}{c}{\textbf{0.9177}} & \multicolumn{2}{c}{0.9482} & \multicolumn{2}{c}{0.8894} \\
& Artkit & \multicolumn{2}{c}{0.9430} & \multicolumn{2}{c}{0.9010} & \multicolumn{2}{c}{0.8838} & \multicolumn{2}{c}{0.9052} & \multicolumn{2}{c}{0.8099} & \multicolumn{2}{c}{0.9147} & \multicolumn{2}{c}{0.9409} & \multicolumn{2}{c}{0.8962} \\
\bottomrule
\end{tabular}

\vspace{2pt}
\begin{minipage}{\linewidth}
\scriptsize
\textit{Note:} DSPy methods show results under smaller (S) and larger (L) training sets.
\end{minipage}
\vspace{0mm}
\end{table*}

\begin{table*}[htbp]
\centering
\caption{FinDER-HD F1 by reasoning type. Best score in each column is bolded.}
\label{tab:finder_reasoning_f1}
\scriptsize
\setlength{\tabcolsep}{3pt}
\renewcommand{\arraystretch}{1.08}
\begin{tabular}{ll*{7}{cc}}
\toprule
\textbf{Family} & \textbf{Method}
& \multicolumn{2}{c}{\textbf{Qual.}}
& \multicolumn{2}{c}{\textbf{Quant.}}
& \multicolumn{2}{c}{\textbf{Add.}}
& \multicolumn{2}{c}{\textbf{Sub.}}
& \multicolumn{2}{c}{\textbf{Mult.}}
& \multicolumn{2}{c}{\textbf{Div.}}
& \multicolumn{2}{c}{\textbf{Comp.}} \\
\cmidrule(lr){3-4}\cmidrule(lr){5-6}\cmidrule(lr){7-8}\cmidrule(lr){9-10}
\cmidrule(lr){11-12}\cmidrule(lr){13-14}\cmidrule(lr){15-16}
& & S & L & S & L & S & L & S & L & S & L & S & L & S & L \\
\midrule
\multirow{7}{*}{DSPy}
& Baseline & 0.8411 & 0.8287 & 0.8356 & 0.8394 & 0.9197 & 0.9037 & 0.8804 & 0.8738 & 0.8037 & 0.8113 & 0.8326 & 0.8608 & 0.8196 & 0.8216 \\
& BFS & 0.7953 & 0.9062 & 0.8341 & 0.8867 & 0.9091 & 0.9353 & 0.8713 & \textbf{0.9167} & 0.7614 & 0.8000 & 0.8831 & 0.9167 & 0.8158 & \textbf{0.8836} \\
& BFS+Optuna & \textbf{0.9391} & 0.8776 & \textbf{0.8943} & 0.8659 & \textbf{0.9517} & 0.9209 & \textbf{0.9439} & 0.9151 & \textbf{0.8821} & 0.7961 & \textbf{0.9440} & 0.9000 & \textbf{0.8667} & 0.8516 \\
& KNNFewShot & 0.7768 & 0.8116 & 0.8535 & 0.8524 & 0.9173 & 0.9254 & 0.8922 & 0.8725 & 0.7882 & 0.8116 & 0.8889 & 0.8755 & 0.6802 & 0.8369 \\
& COPRO & 0.8603 & 0.8630 & 0.8590 & 0.8466 & 0.9118 & \textbf{0.9669} & 0.9202 & \textbf{0.9167} & 0.8235 & 0.7799 & 0.8917 & 0.8259 & 0.7224 & 0.8343 \\
& MIPRO & 0.8085 & 0.8842 & 0.8525 & \textbf{0.8886} & 0.9104 & 0.9343 & 0.8835 & 0.9143 & 0.8263 & 0.8396 & 0.8673 & \textbf{0.9268} & 0.6694 & 0.8758 \\
& GEPA & 0.8221 & 0.8372 & 0.8335 & 0.8448 & 0.9353 & 0.9185 & 0.8458 & 0.8750 & 0.8019 & 0.8241 & 0.8370 & 0.8511 & 0.8205 & 0.8289 \\
\midrule
\multirow{4}{*}{Fine-tuned}
& Lynx-8B & \multicolumn{2}{c}{0.6655} & \multicolumn{2}{c}{0.7039} & \multicolumn{2}{c}{0.7903} & \multicolumn{2}{c}{0.7677} & \multicolumn{2}{c}{0.6869} & \multicolumn{2}{c}{0.7721} & \multicolumn{2}{c}{0.6555} \\
& Lynx-70B-4bit & \multicolumn{2}{c}{0.8221} & \multicolumn{2}{c}{0.8714} & \multicolumn{2}{c}{0.8408} & \multicolumn{2}{c}{0.9058} & \multicolumn{2}{c}{0.8145} & \multicolumn{2}{c}{0.8949} & \multicolumn{2}{c}{0.7828} \\
& Granite-3.2-8B-LoRA & \multicolumn{2}{c}{0.2481} & \multicolumn{2}{c}{0.2080} & \multicolumn{2}{c}{0.2326} & \multicolumn{2}{c}{0.2362} & \multicolumn{2}{c}{0.0645} & \multicolumn{2}{c}{0.2128} & \multicolumn{2}{c}{0.2312} \\
& Granite-Guardian-3.2-5B & \multicolumn{2}{c}{0.8714} & \multicolumn{2}{c}{0.8121} & \multicolumn{2}{c}{0.8590} & \multicolumn{2}{c}{0.8797} & \multicolumn{2}{c}{0.7686} & \multicolumn{2}{c}{0.8244} & \multicolumn{2}{c}{0.7961} \\
\midrule
Encoder
& LettuceDetect & \multicolumn{2}{c}{0.2982} & \multicolumn{2}{c}{0.0452} & \multicolumn{2}{c}{0.1707} & \multicolumn{2}{c}{0.1157} & \multicolumn{2}{c}{0.0000} & \multicolumn{2}{c}{0.0000} & \multicolumn{2}{c}{0.0275} \\
\midrule
\multirow{7}{*}{LLM-as-Judge}
& RAGAS (Faithfulness) & \multicolumn{2}{c}{0.5367} & \multicolumn{2}{c}{0.7280} & \multicolumn{2}{c}{0.7538} & \multicolumn{2}{c}{0.8182} & \multicolumn{2}{c}{0.6702} & \multicolumn{2}{c}{0.7838} & \multicolumn{2}{c}{0.6970} \\
& RAGAS (AspectCritic) & \multicolumn{2}{c}{0.7246} & \multicolumn{2}{c}{0.8345} & \multicolumn{2}{c}{0.8690} & \multicolumn{2}{c}{0.8796} & \multicolumn{2}{c}{0.8257} & \multicolumn{2}{c}{0.8492} & \multicolumn{2}{c}{0.8153} \\
& DeepEval & \multicolumn{2}{c}{0.7196} & \multicolumn{2}{c}{0.7262} & \multicolumn{2}{c}{0.7294} & \multicolumn{2}{c}{0.7744} & \multicolumn{2}{c}{0.7010} & \multicolumn{2}{c}{0.7315} & \multicolumn{2}{c}{0.7193} \\
& Uptrain & \multicolumn{2}{c}{0.7975} & \multicolumn{2}{c}{0.8018} & \multicolumn{2}{c}{0.8344} & \multicolumn{2}{c}{0.8462} & \multicolumn{2}{c}{0.6571} & \multicolumn{2}{c}{0.8819} & \multicolumn{2}{c}{0.7955} \\
& Arize & \multicolumn{2}{c}{0.8089} & \multicolumn{2}{c}{0.8513} & \multicolumn{2}{c}{0.8702} & \multicolumn{2}{c}{0.9100} & \multicolumn{2}{c}{0.7576} & \multicolumn{2}{c}{0.8655} & \multicolumn{2}{c}{0.8516} \\
& CometML & \multicolumn{2}{c}{\textbf{0.9236}} & \multicolumn{2}{c}{0.8771} & \multicolumn{2}{c}{0.9130} & \multicolumn{2}{c}{0.9065} & \multicolumn{2}{c}{\textbf{0.8532}} & \multicolumn{2}{c}{0.8889} & \multicolumn{2}{c}{\textbf{0.8667}} \\
& Artkit & \multicolumn{2}{c}{0.9044} & \multicolumn{2}{c}{0.8540} & \multicolumn{2}{c}{0.8725} & \multicolumn{2}{c}{0.9174} & \multicolumn{2}{c}{0.7753} & \multicolumn{2}{c}{0.8618} & \multicolumn{2}{c}{0.8533} \\
\bottomrule
\end{tabular}

\vspace{2pt}
\begin{minipage}{\linewidth}
\scriptsize
\textit{Note:} DSPy methods show results under smaller (S) and larger (L) training sets.
\end{minipage}
\vspace{0mm}
\end{table*}

\subsection{Long-Context Robustness on PHANTOM}

Table~\ref{tab:phantom_summary} reports PHANTOM results under long financial contexts. Context length is the dominant stressor: performance declines substantially as context grows from 500 tokens to 30K, although the magnitude of degradation varies considerably across methods. This degradation reflects a distinct failure mode from the topic and reasoning heterogeneity observed in FinDER-HD: even when evidence is present, surrounding filing text can dilute or compete with the decisive support needed for faithfulness verification.

GEPA achieves the strongest overall PHANTOM performance, achieving the highest overall F1 under both smaller and larger training settings and remaining robust across context lengths, evidence positions, and filing types. At 500 tokens, BootstrapFewShot with Optuna remains highly competitive, but demonstration-selection methods degrade sharply as context grows.     Performance trajectories begin to diverge at 2K, and the separation becomes pronounced between 5K and 10K. BootstrapFewShot with Optuna, BootstrapFewShot, and MIPRO lose substantial F1 from 500 to 30K tokens, while COPRO and GEPA remain more stable. These results suggest that demonstration-heavy optimization is less robust as the input context grows. One plausible contributor is the additional prompt overhead introduced by demonstrations. By contrast, instruction- and reflection-oriented methods, particularly COPRO and GEPA, maintain substantially higher F1 under long contexts.

The context-length $\times$ position tests in Table~\ref{tab:phantom_context_position_tests} show that positional effects are secondary to context length. Position becomes statistically clearer at 20K and 30K tokens, although the descriptive means begin to favor beginning-position evidence by 10K. Holm-adjusted pairwise comparisons show that beginning-position evidence outperforms both middle and end positions at these lengths. At 30K, end-position evidence also modestly outperforms middle-position evidence. Overall, the pattern is more consistent with a primacy-dominant with mild middle-position weakness, rather than a uniform lost-in-the-middle effect. This supports a cumulative context-dilution explanation: semantically related but non-decisive filing text creates distractors that become more harmful as documents grow longer.

Precision--recall diagnostics further show that similar F1 scores can reflect different operational behavior. Arize and CometML are strong long-context baselines but lean toward accepting answers as faithful, while demonstration-selection methods such as BootstrapFewShot with Optuna and KNNFewShot are more conservative and over-reject faithful answers under long context. GEPA achieves the most favorable balance among high-F1 methods. Finally, LettuceDetect exhibits a sharp degradation between 2K and 5K tokens, consistent with limitations arising from long-input processing and/or truncation. This motivates truncation-aware preprocessing or evidence localization before long-document deployment.

\begin{table*}[t]
\caption{PHANTOM long-context hallucination detection results. 
  \textbf{Bold} indicates best F1 score.}
\label{tab:phantom_summary}
\scriptsize
\setlength{\tabcolsep}{3.2pt}
\begin{tabular}{llc rrr rrrrrr rrr}
\toprule
\multirow{2}{*}{Family} & \multirow{2}{*}{Method} & \multirow{2}{*}{Tr.}
  & \multicolumn{3}{c}{Overall}
  & \multicolumn{6}{c}{Context Length F1}
  & \multicolumn{3}{c}{Position F1} \\
\cmidrule(lr){4-6} \cmidrule(lr){7-12} \cmidrule(lr){13-15}
 & & & F1 & Prec & Rec
  & 500 & 2K & 5K & 10K & 20K & 30K
  & Beg & Mid & End \\
\midrule
\multirow{14}{*}{DSPy}
 & Baseline        & S & 0.6389 & 0.6511 & 0.6271 & 0.8365 & 0.8026 & 0.7078 & 0.5395 & 0.4842 & 0.3988 & 0.5952 & 0.6211 & 0.6484 \\
 &                 & L & 0.6878 & 0.6252 & 0.7643 & 0.8279 & 0.7788 & 0.7467 & 0.7126 & 0.5482 & 0.4473 & 0.6977 & 0.6634 & 0.6699 \\
\cmidrule(l){2-15}
 & BFS             & S & 0.5680 & 0.7960 & 0.4415 & 0.8354 & 0.7300 & 0.6426 & 0.4982 & 0.3842 & 0.3053 & 0.5572 & 0.5301 & 0.5438 \\
 &                 & L & 0.6468 & 0.7763 & 0.5543 & 0.8769 & 0.8379 & 0.7503 & 0.5838 & 0.4222 & 0.2191 & 0.6483 & 0.6197 & 0.6093 \\
\cmidrule(l){2-15}
 & BFS+Optuna      & S & 0.6278 & 0.7908 & 0.5206 & \textbf{0.9011} & 0.8452 & 0.7230 & 0.5417 & 0.3964 & 0.1727 & 0.6198 & 0.5979 & 0.5899 \\
 &                 & L & 0.5868 & 0.7530 & 0.4807 & 0.8966 & 0.5993 & 0.5411 & 0.6320 & 0.5805 & 0.3666 & 0.5473 & 0.5464 & 0.5793 \\
\cmidrule(l){2-15}
 & KNNFewShot      & S & 0.5435 & 0.8320 & 0.4036 & 0.8203 & 0.7051 & 0.6324 & 0.4634 & 0.3502 & 0.2545 & 0.5393 & 0.5134 & 0.4981 \\
 &                 & L & 0.4704 & 0.8319 & 0.3280 & 0.8313 & 0.6768 & 0.5554 & 0.3979 & 0.2243 & \textdagger & 0.4509 & 0.4470 & 0.4011 \\
\cmidrule(l){2-15}
 & COPRO           & S & 0.7456 & 0.6393 & 0.8943 & 0.8534 & 0.7890 & 0.7613 & 0.7390 & 0.7000 & 0.6812 & 0.7679 & 0.7164 & 0.7288 \\
 &                 & L & 0.7509 & 0.6472 & 0.8941 & 0.8575 & 0.8014 & 0.7746 & 0.7364 & 0.6970 & 0.6896 & 0.7764 & 0.7255 & 0.7274 \\
\cmidrule(l){2-15}
 & MIPRO           & S & 0.6393 & 0.8023 & 0.5314 & 0.8768 & 0.8500 & 0.7149 & 0.5279 & 0.4029 & 0.3507 & 0.6492 & 0.6002 & 0.6034 \\
 &                 & L & 0.5698 & 0.7328 & 0.4661 & 0.8884 & 0.7515 & 0.6199 & 0.4540 & 0.3658 & 0.3503 & 0.5966 & 0.5437 & 0.4703 \\
\cmidrule(l){2-15}
 & \textbf{GEPA}   & S & \textbf{0.8238} & 0.7573 & 0.9031 & 0.8831 & \textbf{0.8538} & \textbf{0.8614} & \textbf{0.7766} & \textbf{0.7877} & \textbf{0.7996} & \textbf{0.8499} & \textbf{0.8088} & \textbf{0.7964} \\
 &                 & L & \textbf{0.8396} & 0.7968 & 0.8871 & \textbf{0.9137} & \textbf{0.8964} & \textbf{0.8561} & \textbf{0.8317} & \textbf{0.8061} & \textbf{0.7626} & \textbf{0.8749} & \textbf{0.8115} & \textbf{0.8166} \\
\midrule
\multirow{2}{*}{Fine-tuned}
 & Lynx-8B         &   & 0.5213 & 0.6531 & 0.4338 & 0.7867 & 0.7713 & 0.7497 & \textdagger & \textdagger & \textdagger & 0.4952 & 0.4919 & 0.4913 \\
 & Lynx-70B-4bit& & 0.5515& 0.5764& 0.5287& 0.7479& 0.7316& 0.6754& 0.0299& 0.0235& \textdagger& 0.7062& 0.7035&0.6272\\
 & Granite-3.2-8B-LoRA& & 0.5332& 0.5902& 0.4862& 0.3618& 0.4687& 0.5279& 0.6013& \textdagger& \textdagger& 0.5278& 0.5256&0.5293\\
 & Granite-Guard.  &   & 0.4642 & 0.5574 & 0.3977 & 0.6759 & 0.6719 & 0.6214 & 0.1815 & \textdagger & \textdagger & 0.4318 & 0.4306 & 0.4557 \\
\midrule
Encoder
 & LettuceDetect   &   & 0.4184 & 0.6843 & 0.3013 & 0.7302 & 0.7335 & 0.3316 & 0.1431 & 0.0773 & 0.0619 & 0.3574 & 0.3930 & 0.3927 \\
\midrule
\multirow{7}{*}{\shortstack[l]{LLM-as-\\Judge}}
 & RAGAS (Faith.)  &   & 0.6860 & 0.5371 & 0.9491 & 0.6884 & 0.6907 & 0.6842 & 0.6849 & 0.6857 & 0.6826 & 0.6847 & 0.6862 & 0.6865 \\
 & RAGAS (Aspect)  &   & 0.4994 & 0.6319 & 0.4128 & 0.5399 & 0.6058 & 0.5368 & 0.4411 & 0.3988 & 0.4297 & 0.5640 & 0.4712 & 0.4313 \\
 & DeepEval        &   & 0.6504 & 0.4946 & 0.9496 & 0.6532 & 0.6444 & 0.6452 & 0.6519 & 0.6524 & 0.6568 & 0.6449 & 0.6525 & 0.6529 \\
 & Uptrain         &   & 0.6301 & 0.4918 & 0.8765 & 0.6245 & 0.6342 & 0.6421 & 0.6361 & 0.6189 & 0.6160 & 0.6351 & 0.6233 & 0.6328 \\
 & Arize           &   & 0.7633 & 0.6703 & 0.8864 & 0.7936 & 0.7854 & 0.7888 & 0.7602 & 0.7349 & 0.7230 & 0.7959 & 0.7326 & 0.7535 \\
 & CometML         &   & 0.7490 & 0.6789 & 0.8354 & 0.8058 & 0.7883 & 0.7790 & 0.7473 & 0.7031 & 0.6722 & 0.7964 & 0.7210 & 0.7127 \\
 & Artkit          &   & 0.5461 & 0.4700 & 0.6516 & 0.5098 & 0.5356 & 0.5381 & 0.5376 & 0.5599 & 0.5806 & 0.5495 & 0.5305 & 0.5653 \\
\bottomrule
\end{tabular}

\vspace{2pt}
\begin{minipage}{\linewidth}
\scriptsize
\textit{Note:} DSPy methods show results under smaller (\textbf{S}: 20-example) and larger (\textbf{L}: 100-example) training sets (Tr.). Non-DSPy methods are training-size independent. Context-length columns report F1; infeasible model--condition pairs (context exceeds model input limit) are marked \textdagger{} and excluded from aggregate calculations. Lynx-8B and Lynx-70B-4bit infeasible at 10K, 20K, 30K, and 30K, respectively; Granite-3.2-8B-LoRA and Granite-Guardian at 20K, 30K; KNNFewShot at 30K. 10-K and DEF 14A filing types show consistent within-method gaps $\leq$0.04 F1 and are pooled.
\end{minipage}
\vspace{0mm}
\end{table*}

\begin{table}[t]
\centering
\caption{PHANTOM Context-length $\times$ evidence-position statistical tests.}
\label{tab:phantom_context_position_tests}
\scriptsize
\setlength{\tabcolsep}{3pt}
\renewcommand{\arraystretch}{1.05}
\begin{tabular}{l c ccc c ccc}
\toprule
\textbf{Length} & \textbf{$n$} &
\textbf{Beg.} & \textbf{Mid.} & \textbf{End} &
\textbf{Friedman $p$} &
\textbf{Beg. $>$ Mid.} &
\textbf{Beg. $>$ End} &
\textbf{End $>$ Mid.} \\
\midrule
2K  & 29 & 0.732 & 0.726 & 0.722 & $1.23{\times}10^{-1}$ & $4.62{\times}10^{-2}$ & $1.79{\times}10^{-1}$ & $1.79{\times}10^{-1}$ \\
5K  & 29 & 0.639 & 0.641 & 0.626 & $9.92{\times}10^{-2}$ & $4.75{\times}10^{-1}$ & $2.75{\times}10^{-1}$ & $9.05{\times}10^{-1}$ \\
10K & 28 & 0.525 & 0.500 & 0.502 & $1.31{\times}10^{-1}$ & $1.24{\times}10^{-2}$ & $1.21{\times}10^{-1}$ & $3.75{\times}10^{-1}$ \\
20K & 26 & 0.484 & 0.438 & 0.441 & $\mathbf{6.00{\times}10^{-3}}$ & $\mathbf{4.88{\times}10^{-4}}$ & $\mathbf{7.64{\times}10^{-4}}$ & $2.42{\times}10^{-1}$ \\
30K & 24 & 0.458 & 0.409 & 0.424 & $\mathbf{2.26{\times}10^{-2}}$ & $\mathbf{3.68{\times}10^{-3}}$ & $\mathbf{2.58{\times}10^{-2}}$ & $\mathbf{4.07{\times}10^{-2}}$ \\
\bottomrule
\end{tabular}
\vspace{0.25em}
\begin{flushleft}
\scriptsize
\textit{Note:} Beg., Mid., and End report mean F1 across feasible paired method configurations. Pairwise columns report Holm-adjusted one-sided Wilcoxon signed-rank $p$-values. Significant pairwise values are bolded only when the corresponding Friedman omnibus test is significant at $\alpha=0.05$.
\end{flushleft}
\vspace{0mm}
\end{table}

\begin{figure}[htbp]
    \centering
    \includegraphics[width=0.95\columnwidth]{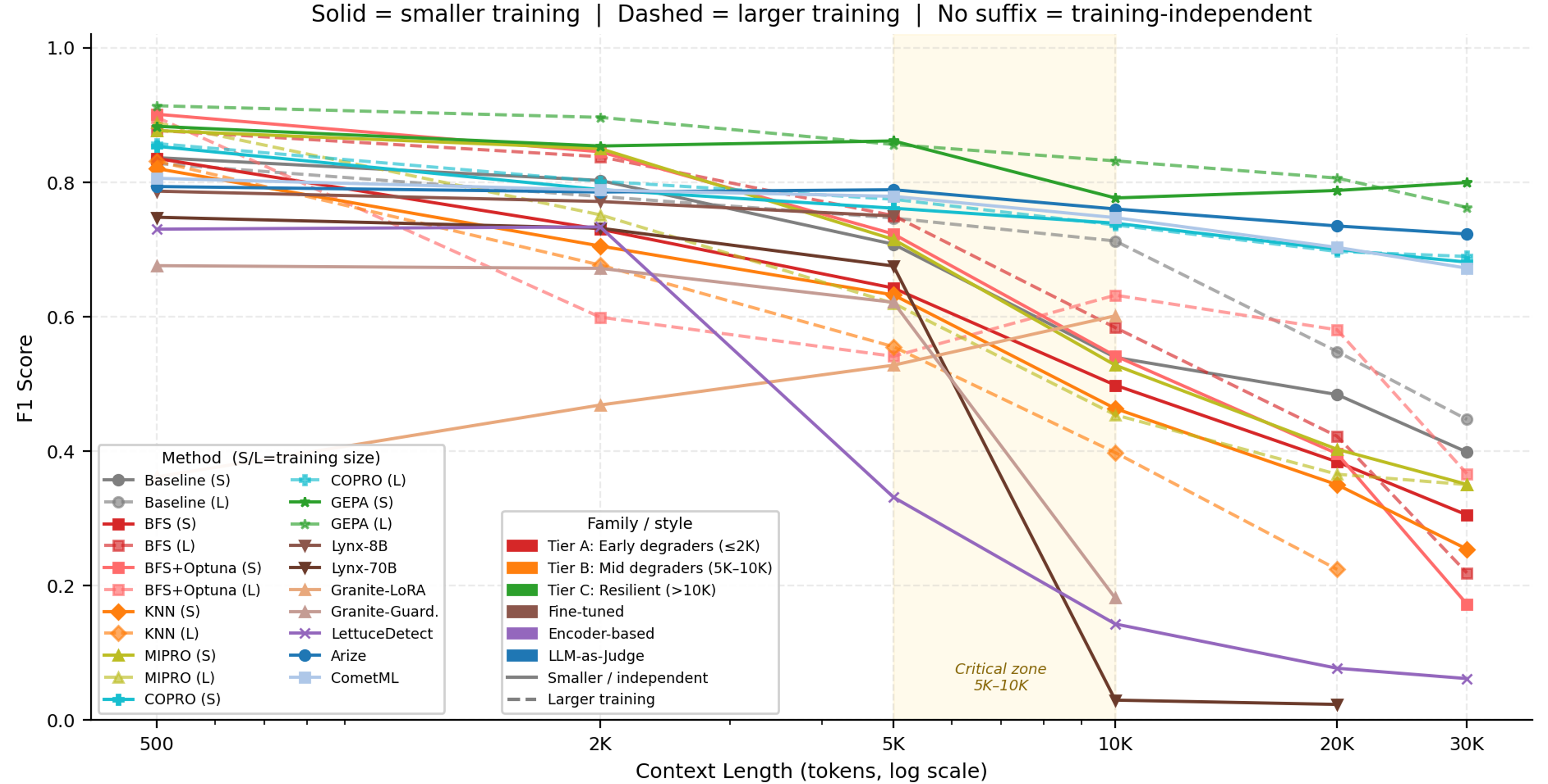}
    \caption{PHANTOM Degradation Curves.}
    \label{fig:phantom-degradation-curves}

\vspace{2mm}
\begin{minipage}{\linewidth}
\scriptsize
\textit{Note:} {\textbf{(i) Three-tier structure.}
Methods separate into early-degrading (Baseline, BFS variants, KNN, MIPRO),
mid-range (COPRO, GEPA smaller), and resilient (GEPA larger, Arize, CometML) tiers.
BFS\texttt{+}Optuna (smaller) records the steepest decline ($\Delta{=}{-}0.729$,
from F1 0.901 at 500 tokens to 0.173 at 30K);
COPRO (smaller) is the most robust DSPy method ($\Delta{=}{-}0.172$,
from 0.853 to 0.681).
\textbf{(ii) Lynx-70B-4bit abrupt collapse.}
After stable performance through 5K tokens (F1 0.675), Lynx-70B-4bit collapses
at 10K (F1 0.030, recall 0.015), consistent with context-window truncation or other long-input processing limitations that may remove or weaken access to the evidence bearing segment. Notably, the smaller Lynx-8B does not exhibit this collapse within its feasible range.
\textbf{(iii) Granite-3.2-8B-LoRA-instruct inverted pattern.}
This is the only method with monotonically \emph{increasing} F1 across context lengths
(0.362 at 500 tokens to 0.601 at 10K), driven by a shift from strong precision bias
(precision 0.714, recall 0.242 at 500 tokens) toward balanced detection
(precision 0.500, recall 0.754 at 10K), consistent with a calibration artefact
in the LoRA fine-tuning.}
\end{minipage}
\vspace{0mm}
\end{figure}

\begin{figure}[htbp]
    \centering
    \includegraphics[width=0.9\columnwidth]{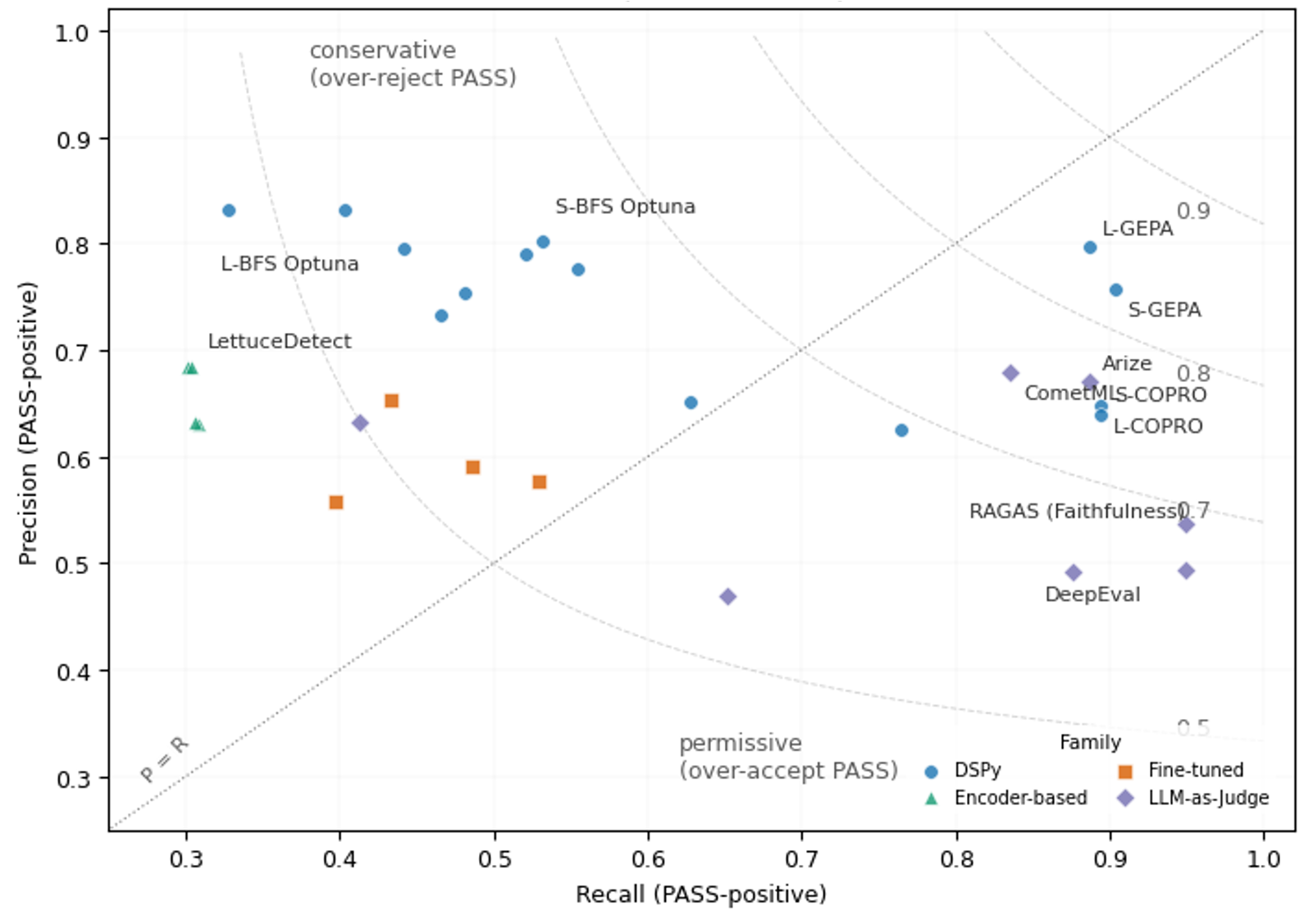}
    \caption{Precision--Recall Profiles on PHANTOM.}
    \label{fig:phantom-pr}
    \vspace{0mm}
\end{figure}

\begin{figure}[htbp]
    \centering
    \includegraphics[width=0.95\columnwidth]{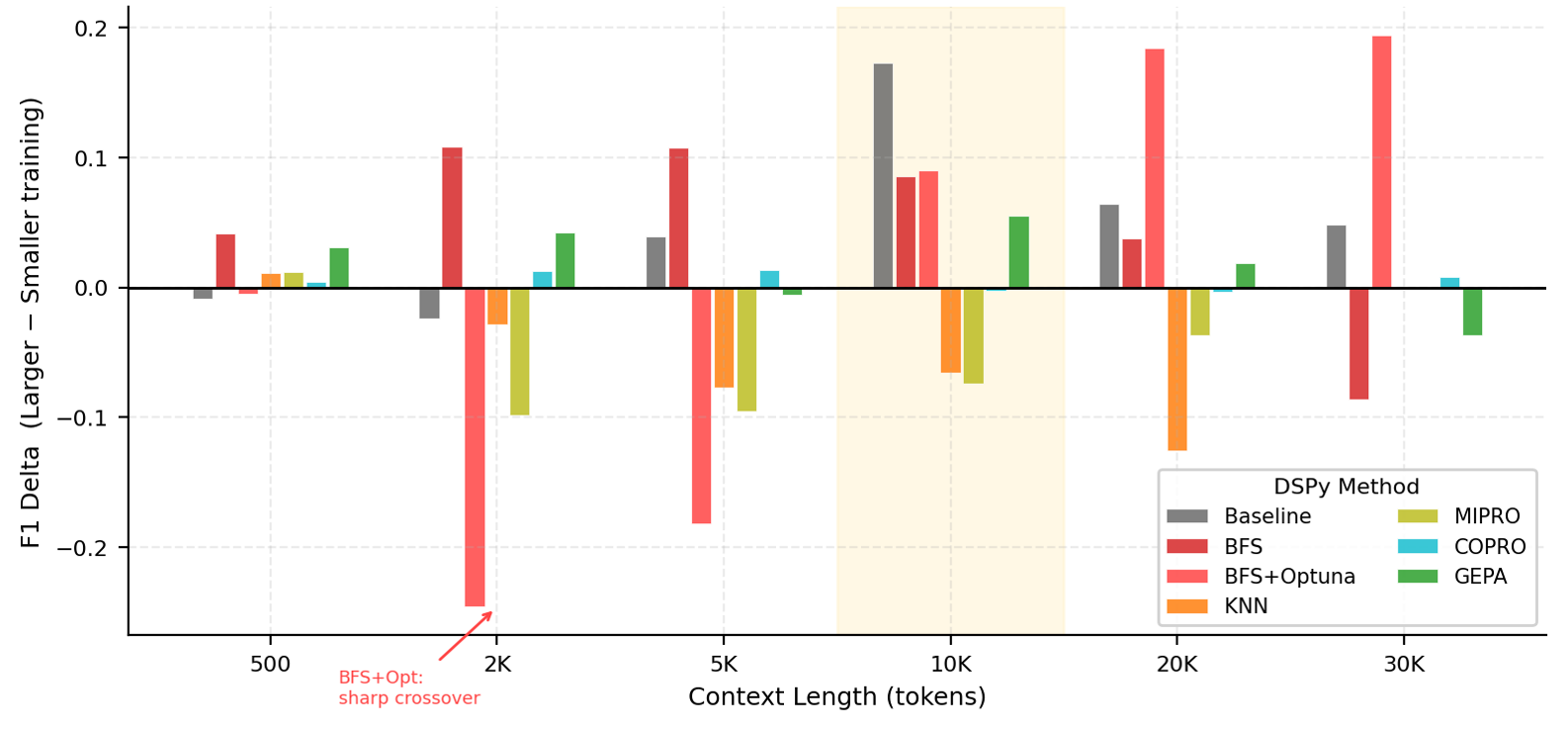}
    \caption{Effect of DSPy training-set size on PHANTOM F1.}
    \label{fig:phantom-delta}

\vspace{2mm}
\begin{minipage}{\linewidth}
\scriptsize
\textit{Note:} {Training set size effects are method-specific and context-dependent rather than
uniformly beneficial.
\textbf{(i) BFS\texttt{+}Optuna crossover.}
Larger training substantially \emph{hurts} at intermediate contexts
($-$0.246 F1 at 2K, $-$0.182 at 5K) but \emph{helps} at long contexts
($+$0.184 at 20K, $+$0.194 at 30K), indicating that additional demonstrations
over-specialise the Optuna-selected prompt for short-context patterns while
providing marginal structural guidance at extreme lengths.
\textbf{(ii) KNN consistently degrades with more data.}
Larger training reduces F1 at every feasible context length beyond 500 tokens
(e.g., $-$0.077 at 5K, $-$0.126 at 20K), consistent with more examples
introducing noisier nearest-neighbour retrievals that misalign with
long-context evidence structure.
\textbf{(iii) COPRO is training-size invariant.}
Deltas remain within $\pm$0.013 across all context lengths, showing that
instruction-only optimisation is insensitive to the number of available
training examples.
\textbf{(iv) GEPA rebound at 30K.}
Larger training improves GEPA at 500 through 20K tokens (peak gain $+$0.055 at 10K)
but reverses at 30K ($-$0.037), suggesting that at extreme context lengths
the richer demonstration set adds optimisation burden that outweighs its benefit.}
\end{minipage}
\vspace{0mm}
\end{figure}

\section{Discussion}

The combined FinDER-HD and PHANTOM results reveal two distinct sources of
detector fragility: FinDER-HD exposes semantic and reasoning heterogeneity
across financial content, while PHANTOM exposes sensitivity to filing-scale
context and evidence placement. Operationally, a detector that transfers
well across financial topics may still fail under long-document
conditions, and vice versa.

Method families offer complementary strengths across regimes. DSPy few-shot
optimization suits low-data, short- to moderate-context settings where
labeled data is scarce and fine-tuning is constrained by cost, governance,
or infrastructure; BootstrapFewShot and BootstrapFewShot with Optuna
perform strongly on FinDER-HD and short-context PHANTOM. Under long
context, however, few-shot demonstrations become counterproductive, while
instruction- and reflection-oriented optimization, especially
GEPA, is less exposed to this burden and remains substantially more
robust across context lengths, positions, and filing types, combining the
highest overall F1 with a balanced precision--recall profile.

LLM-as-Judge methods work well when scoring behavior aligns with the
target task: CometML is among the strongest, most stable methods on
FinDER-HD, and Arize/CometML remain robust on PHANTOM, making judge-style
systems useful guardrail components when rapid deployment and low
engineering overhead are priorities. Their long-context stability is
partly recall-driven, however, and the uniform 0.5 threshold used here is
unlikely to be optimal for every method; calibration should align
false-acceptance and false-rejection rates with the application's cost
structure.

Two further regime-dependent effects emerge. Evidence position matters
most at filing-scale lengths, with a clear beginning-position advantage at
20K--30K tokens, indicating that positional sensitivity intensifies as
documents grow. Training-set size effects are similarly non-monotonic:
GEPA's 30K F1 decreases from 0.800 to 0.763 with more training data,
BootstrapFewShot with Optuna crosses over (worse at short-to-intermediate
lengths, better from 10K onward), and COPRO stays comparatively
insensitive, so validation sets should cover the intended context-length
regime, or optimizers may select prompts that fail at filing scale.
Encoder-based detectors provide useful span-level signals in
annotation-aligned settings but degrade beyond practical input limits or
on numerical/compositional reasoning.

For deployment, detector choice should match the operating regime: few-shot
prompt optimization is a strong, efficient baseline for short- or
moderate-context, limited-label settings; long filings favor instruction-
or reflection-oriented optimization paired with evidence localization,
retrieval compression, or two-stage verification; judge-style methods
remain useful baselines once thresholds are calibrated to application risk
tolerance; and encoder-based span detectors require truncation-aware
preprocessing before long-document deployment.

Finally, strong performance on annotation-aligned public benchmarks
contrasted with weaker finance-specific transfer suggests a single public
benchmark may overestimate cross-domain deployment reliability; controlled
finance-specific benchmarks complement this by testing generalization to
new financial contexts. Together, these results motivate an evaluation
protocol for financial RAG guardrails combining aggregate metrics with
topic- and reasoning-level breakdowns, long-context stress tests,
positional robustness, feasibility reporting, threshold calibration, and
label-bias diagnostics, identifying not just the best detector on
average, but which is appropriate for a given use case, document regime,
and risk tolerance.

Several limitations remain. FinDER-HD relies on synthetically generated
unfaithful answers and may not capture the full distribution of naturally
occurring financial hallucinations. Cross-family comparisons are
system-level rather than controlled comparisons of optimization strategy,
since methods differ in underlying model capacity, context windows, and
inference infrastructure. Prompt-optimization procedures can also be
stochastic, so small differences between closely performing configurations
should be interpreted cautiously, and strong performance on
annotation-aligned public benchmarks does not necessarily imply transfer
to finance-specific or filing-scale settings.

\section{Conclusion}
Hallucination detection cannot be characterized by a single aggregate score: method rankings shift substantially across HaluBench, RAGTruth, FinDER-HD, and PHANTOM, so public-benchmark performance does not reliably predict finance-domain or long-context behavior. FinDER-HD exposes substantial variation across financial topics and reasoning types (narrative, quantitative, arithmetic, and compositional), while PHANTOM shows that long-context faithfulness detection introduces distinct challenges tied to context length, evidence position, distractor-rich filing text, and context-window feasibility.

Each method family nonetheless offers practical value under different regimes. DSPy-based prompt optimization is competitive under limited supervision, especially in short- to moderate-context settings; under long context, robustness depends on optimization style, with demonstration-heavy few-shot methods degrading as documents grow while instruction- and reflection-oriented optimization, especially GEPA, remains substantially more robust across context lengths, evidence positions, and filing types. Selected LLM-as-Judge methods (Arize, CometML) perform strongly in finance-heavy and long-context settings but require threshold calibration and bias diagnostics, while fine-tuned and encoder-based detectors remain sensitive to training distribution, annotation granularity, and domain transfer. These findings motivate a deployment-oriented evaluation protocol for financial RAG guardrails that assesses topic- and reasoning-type robustness, long-context degradation, positional sensitivity, threshold calibration, prediction bias, and context-window feasibility beyond aggregate F1, with future work extending toward larger long-context training runs, evidence-localization and retrieval-compression pipelines, hybrid prompt--weight optimization, and alignment objectives that reward evidence-grounded, calibrated, position-invariant detection.

\begin{acks}
The views expressed here are those of the authors alone and not of BlackRock, Inc.
\end{acks}


\bibliographystyle{ACM-Reference-Format}
\bibliography{sample-base}

\appendix
\section{Prompt Specifications}\label{app:prompt}
In this appendix, we provide details of the prompts used in the experiments in this study (Table~\ref{tab:prompt_templates}).

\begin{table}[htbp]
\centering
\caption{Prompt Templates Used in the Detection and Synthesis Pipeline}
\label{tab:prompt_templates}
\scriptsize
\setlength{\tabcolsep}{3pt}
\renewcommand{\arraystretch}{1.05}
\begin{tabularx}{\columnwidth}{p{0.28\columnwidth} X}
\toprule
\textbf{Component} & \textbf{Prompt Template} \\
\midrule

DSPy Hallucination Detection Base Prompt &
Given the following \texttt{DOCUMENT} and \texttt{ANSWER}, determine whether the \texttt{ANSWER} is faithful to the contents of the \texttt{DOCUMENT}. The \texttt{ANSWER} must not introduce information beyond the provided context and must not contradict the \texttt{DOCUMENT}.

\vspace{0.35em}
\noindent\texttt{DOCUMENT: \{context\}}

\noindent\texttt{ANSWER: \{answer\}}

\vspace{0.35em}
Return a JSON object with two keys: \texttt{REASONING} and \texttt{SCORE}. The \texttt{SCORE} should be \texttt{PASS} if the answer is faithful and \texttt{FAIL} otherwise. \\

\midrule

FinDER-HD Hallucinated Sample Synthesis Prompt &
The user will provide a \texttt{QUESTION} and \texttt{GOLDEN ANSWER} with some \texttt{REFERENCE} information. Your job is to rewrite the \texttt{GOLDEN ANSWER} in the form of an \texttt{UNFAITHFUL ANSWER} which answers the \texttt{QUESTION} but subtly contradicts the \texttt{GOLDEN ANSWER} and \texttt{REFERENCE}.

\vspace{0.35em}
For example:

\vspace{0.25em}
\noindent\texttt{QUESTION: ``What is the weight limit for Express Delivery?''}

\noindent\texttt{REFERENCE: ``The weight limit for Express Delivery is 30 kg.''}

\noindent\texttt{GOLDEN ANSWER: ``The weight limit is 30 kg.''}

\noindent\texttt{UNFAITHFUL ANSWER: ``The weight limit is 50 kg.''} \\

\bottomrule
\end{tabularx}
\vspace{0mm}
\end{table}

\section{Exploratory Hybrid Prompt--Weight Optimization}
We additionally probe BetterTogether, which jointly optimizes prompts and weights, under a different RAGTruth split and base model; we treat it as exploratory and exclude it from the main ranking. Table~\ref{tab:bettertogether_exploratory} shows strong sensitivity to model scale, validation size, and class balance: Granite-3.2-2B collapses toward the majority class, while Granite-3.2-8B under the full balanced regime improves RAGTruth F1 from 0.279 to 0.470 (roughly $2\times$ recall), suggesting hybrid prompt--weight optimization needs sufficient model capacity and balanced, reliable validation data to pay off.
\begin{table}[htbp]
\centering
\caption{Exploratory BetterTogether results on RAGTruth. Metrics use the hallucinated class as positive.}
\label{tab:bettertogether_exploratory}
\scriptsize
\setlength{\tabcolsep}{3pt}
\renewcommand{\arraystretch}{1.05}
\begin{tabular}{llcccc}
\toprule
\textbf{Setting} & \textbf{Model / Regime} & \textbf{F1 Base} & \textbf{F1 Opt.} & \textbf{Prec. Opt.} & \textbf{Rec. Opt.} \\
\midrule
RAGTruth & 2B larger & 0.205 & 0.205 & -- & 0.169 \\
RAGTruth & 2B full & 0.205 & 0.042 & -- & 0.025 \\
RAGTruth & 2B full, balanced & 0.205 & 0.139 & -- & 0.094 \\
RAGTruth & 8B larger, balanced & 0.279 & 0.246 & 0.357 & 0.188 \\
RAGTruth & 8B full, balanced & 0.279 & 0.470 & 0.472 & 0.469 \\
\bottomrule
\end{tabular}
\vspace{0mm}
\end{table}

\end{document}